\documentclass{article}
\usepackage{ijcai27}

\usepackage{times}
\usepackage{soul}
\usepackage{url}
\usepackage[hidelinks]{hyperref}
\usepackage[utf8]{inputenc}
\usepackage[small]{caption}
\usepackage{graphicx}
\usepackage{amsmath}
\usepackage{amssymb}
\usepackage{amsthm}
\usepackage{booktabs}
\usepackage{algorithm}
\usepackage{algorithmic}
\usepackage[switch]{lineno}
\usepackage{microtype}

\newtheorem{theorem}{Theorem}
\newtheorem{proposition}{Proposition}

\usepackage{xspace}

\newcommand{\coam}{COAM\xspace}

\newcommand{\lvl}{\ell}

\title{The Reset Trap in Reinforcement Learning for Predictive Maintenance}

\begin{document}
\author{
Karol Lynch \and
Achille Belly Fokoue-Nkoutche \and
Anuradha Bhamidipaty \and 
Bhavna Agrawal \and
Elham Khabiri \and
Lilian Mathias Ngweta \and
Nianjun Zhou \and
Srideepika Jayaraman \And\\
Yingjie Li
\affiliations
IBM\\
\emails
karol\_lynch@ie.ibm.com, achille@us.ibm.com, anubham@us.ibm.com, bhavna@us.ibm.com, ekhabiri@us.ibm.com, lilianngweta@ibm.com, jzhou@us.ibm.com, j.srideepika@ibm.com, yingjie@us.ibm.com
}

\maketitle
\begin{abstract}
In many operational problems one action resets a unit.  Maintenance renews an asset and a delivery resupplies a cash machine.  Acting early is wasteful, while acting late risks a failure.  We show that standard deep reinforcement learning falls into a trap here.  Exploration resets units before they wear out, so the agent rarely sees a unit near failure, when a reset is beneficial.  That benefit, a failure avoided, is rare and delayed, so resets end up badly timed.  The trap appears in four domains, three from published datasets, and survives reward shaping, directed exploration and budget-matched tuning.  We propose co-optimised action masking.  A remaining-life predictor forbids resets while a unit is predicted healthy and forces them when predicted failure is imminent.  Both thresholds are tuned on whole-episode cost, and the agent learns timing in between.  We prove that the mask bounds the cost of every allowed policy, and that the failure cost enters only through predictor misses, a rate measurable before agent training.  On 16-unit fleets the masked agent is cheapest in all four domains, beats tuned PPO's one million-step cost within 25,000 steps, and stays cheaper than unmasked PPO even when the predictor misses 40\% of failures.
\end{abstract}

\section{Introduction}
\label{sec:intro}
Engines wear out, battery cells lose capacity and cash machines run empty.  In each case an action buys more time, a new engine, a new cell or a cash delivery, and we call that action a reset.  Acting too early wastes the time that was left, and acting too late risks a failure that costs far more than the reset.  We call these \emph{reset problems}.  Their difficulty for a learner comes from the structure, not the domain.  A reset is cheap and its only benefit is a rare and delayed event that it prevents.

In practice a fleet shares a limited crew, the cost of a reset depends on when it is made, and a unit's condition is known only through monitoring data.  At each step the operator chooses which units to reset, and each choice has knock-on effects.  A reset unit likely needs no attention for a while, a crew used on one unit is not free for another, and a reset postponed may meet a cheaper price or a failure.  That is the sequential decision problem under uncertainty that reinforcement learning (RL) addresses, and deep RL has been applied to maintenance planning for multi-component systems~\cite{andriotis2019,andriotis2021,zhang2020}.

Yet standard RL does badly on reset problems.  On fleets of sixteen units, after 25,000 training steps PPO and QR-DQN cost 67 to 145\% as much as running every unit to failure.  The usual remedies do not fix it.  Tuning the hyperparameters does not remove the problem, directed exploration roughly halves the cost, but leaves it far above what a simple threshold rule achieves.  Reward shaping on the predicted condition makes it worse in three of the four domains, and with ten million training steps, the equivalent of several million unit lives, PPO still makes wasteful resets and still lets forecast failures happen.

\begin{figure}[t]
  \centering
  \includegraphics[width=\columnwidth]{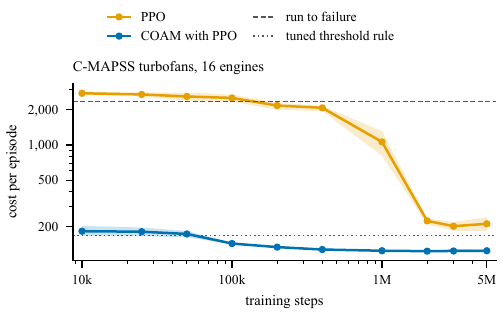}
  \caption{Test cost of PPO and \coam on 16 C-MAPSS turbofans during training (mean and 95\% confidence interval over 5 seeds)}
  \label{fig:teaser}
\end{figure}

We argue that this failure comes from the way RL explores and learns on reset problems, not from the choice of algorithm or its tuning, and we call it the \emph{reset trap}.  It has two parts.  The first is exploration.  Deep RL explores by leaving some randomness in every action it takes, so each step of a unit's healthy life carries some chance of a reset, and those chances compound. Over a long healthy phase even a small chance per step makes it unlikely that the unit ever reaches the states near failure, the only states in which a reset is clearly worth making (Proposition~\ref{prop:trap}).  Undirected exploration is known to take exponential time when a random action is more likely to undo progress than to make it~\cite{whitehead1991complexity}.  A reset problem is worse.  Progress is the likelier outcome at each step, but a single reset undoes all of it, so the number of cycles before a unit first reaches its warning phase is exponential in the length of the healthy phase, at a rate set by the reset probability.  The second part is credit assignment.  A reset's cost is certain and immediate, while its benefit, a failure avoided, is rare and delayed, and for most of a unit's life resetting now rather than one step later changes the cost by almost nothing.  The agent must resolve that small difference from a noisy fleet-level return, and only in the states it rarely reaches.  Its resets end up badly timed.  Healthy units are reset and units near failure are not.

Condition monitoring of industrial equipment is increasingly common~\cite{zonta2020predictive}, enabling predictors that estimate when a particular unit will fail~\cite{lei2018machinery}.  We use such a predictor to prune an agents action space.  \emph{Co-optimised action masking} (\coam) places a two-sided band on each unit's predicted level.  Above the band the reset action is masked from the action space, which removes the random early resets behind the exploration failure.  Below the band a reset is the only feasible action, so a unit fails only if the predictor's warning comes too late.  Between the two thresholds the agent learns when to act.  The thresholds are co-optimised with the agent.  Each candidate band is scored by training an agent inside it on whole-episode cost, with the same tuner and budget that we give the unmasked baseline's hyperparameters.  Action masking itself is standard~\cite{huang2022closer}.  What is new is the diagnosis, the two-sided band on the predictor's output tuned on whole-episode cost, and the analysis.  Theorem~\ref{thm:timing} bounds the cost of every policy the mask allows independently of the failure cost, up to a term proportional to the predictor's miss rate, which can be measured before the agent is trained.

Figure~\ref{fig:teaser} shows the effect on sixteen turbofan engines replaying NASA's C-MAPSS data~\cite{saxena2008damage}.  Unmasked PPO costs more than running every engine to failure for its fist 100,000 steps, then plateaus about 70\% above \coam from two million steps on.  Across our four domains, three of which replay published data, \coam has the lowest cost with sixteen units and is cheaper after 25,000 steps than tuned PPO after a million.  Both sides of the band are needed.  With sixteen units, removing the forbidding zone raises the cost by 23 to 233\% and removing the forcing zone by 11 to 138\%.

Out contributions are as follows.
\begin{itemize}
    \item We identify the reset trap and characterise it in four domains with two families of RL algorithms.  It persists under directed exploration, reward shaping and budget-matched tuning, and deepens with fleet size (Sections~\ref{sec:trap} and \ref{sec:experiments}).

    \item We explain both parts.  Exploration reaches the states near failure with a probability that falls exponentially in the length of the healthy phase (Proposition~\ref{prop:trap}, and inside the band the cost of every allowed policy is bounded independently of the failure cost, up to a term in the predictor's miss rate (Theorem~\ref{thm:timing}).

    \item We propose \coam, a two-sided mask on a remaining-life predictor with thresholds tuned on whole-episode cost together with the agent, which avoids the trap with default RL hyperparameters (Section~\ref{sec:coam}).

    \item We validate it on measured battery cells, C-MAPSS turbofans and cash-machine withdrawals with trained predictors, and show when it helps and when it does not (Sections~\ref{sec:experiments} and \ref{sec:conclusion}).
\end{itemize}
\section{Problem Setting}
\label{sec:setting}
We study \emph{reset problems}, in which the units of a fleet wear out and an operator decides when to reset each one.  A unit might be an engine, a battery cell or a cash machine.  Time is discrete.  The operator looks after $N$ units, and at each step decides which of them, if any, to reset.  A crew can reset at most $M$ of them in a step.

Each unit has a life $L$, the number of steps until it reaches its limit.  An engine wears out, a cell's capacity fades and a cash machine runs out of cash.  A unit that reaches its limit fails, at cost $c_f$.  Resetting it before then costs $c_r \cdot d_t$, where the price $d_t \in [d_{\min}, d_{\max}]$ varies over time but not with the agent's actions.  Both events renew the unit with a new life, so its time in service divides into \emph{cycles} from one renewal to the next, and within a cycle the agent's actions do not change how the unit degrades.  We assume $c_f \geq c_r \cdot d_{\max}$ so that a failure costs at least as much as any reset.  If a failure cost less than every reset, running every unit to failure would be optimal.

The agent does not see $L$.  It sees each unit's \emph{level} $\ell \in [0, 1]$, computed from a predictor's estimate $\hat{\tau}$ of the steps left before the limit as $\ell = \min(\hat{\tau}, \tau_{\max}) / \tau_{\max}$, where 1 means healthy and 0 means at the limit. Because of the cap $\tau_{\max}$, the level stays at 1 while the limit is predicted to be more than $\tau_{\max}$ steps away and decreases only as it approaches.  The predictor, which is fixed before any RL training, may be a model trained on past lives or a trend fitted to recent sensor readings.

In RL terms, the observation at each step is every unit's level along with price information.  The action is a set of at most $M$ units to reset, and the reward is the negative of the step's cost.  The objective is to minimise the long-run average cost per step.  We report the cost per episode of 200 steps.  Each episode starts every unit at a random point in its life, as in a real fleet, whose units are at different stages of wear.  A unit renewed by a reset or a failure starts a fresh life.  Every hyperparameter is chosen on validation episodes, and every reported cost is the mean over 50 test episodes on units used neither in training nor in validation, with the agent taking its most probable action.  We study two standard deep RL algorithms from different families.  PPO~\cite{schulman2017proximal} is an on-policy policy-gradient method, and QR-DQN~\cite{dabney2018distributional} an off-policy distributional value-based method, both from Stable-Baselines3 and SB3-Contrib~\cite{raffin2021sb3}.
\section{The Reset Trap}
\label{sec:trap}
Before describing \coam in depth, we first show how standard RL fails when it is applied to reset problems, and explain why.  First, the states in which a reset pays off come only near the end of a unit's life, and an RL agent that explores stochastically mostly resets units before they reach it.  Second, the cost and the benefit of a reset are badly mismatched in time.  The reset is always paid immediately, while the benefit, an avoided failure, is rare and delayed.  Reset therefore looks like pure cost.

Figure~\ref{fig:teaser} shows the result on 16 turbofan engines.  For the first 100k training steps, unmasked PPO is more expensive than simply running every engine to failure, and even after five million steps its cost is still about 70\% above that of \coam.  The same pattern holds across our environments, and with a value-based learner.  After 25k training steps, unmasked PPO and QR-DQN cost between two-thirds and 1.5 times as much as running every unit to failure.  In contrast, \coam already costs less than a tenth as much at the same stage.

\paragraph{Exploration resets units before resetting is helpful.}  Most deep RL algorithms explore through per-step action randomisation.  Value-based methods such as QR-DQN take a random action with a small probability, and PPO and other policy-gradient methods sample every action from a stochastic policy, which an entropy bonus prevents from becoming deterministic.  Each step of a unit's healthy life is thus a new draw with some chance of a reset.  These probabilities compound: over a long healthy phase, even a small probability per step makes the chances of a unit reaching the warning phase slim.  Thus the agent seldom reaches the states in which reset is helpful.

Proposition~\ref{prop:trap} makes this compounding precise.  It follows a single unit from reset to reset and divides its time in service into cycles.  A cycle begins when the unit is reset, voluntarily or by failure, and the agent's only influence on the unit is when to reset it.  In a cycle, let $L$ be the unit's life, meaning the step at which it would fail if it were not reset first.  The unit's level stays at its healthy value for the first $m$ steps (the healthy phase) and changes only during the last $L-m$ steps (the warning phase).  The probability that the agent resets the unit at step $t$, given the history $h_t$ up to that step, is $p_t$.
\begin{proposition}\label{prop:trap}
Suppose $p_t \ge p > 0$ at every step of the healthy phase.  Then:
\begin{enumerate}
  \renewcommand{\labelenumi}{(\alph{enumi})}
    \item
    A cycle whose healthy phase has a length of $m$ steps gets to the warning phase with probability of at most $(1-p)^m$; if the bound $p_t \ge p$ also holds in the warning phase, it ends in a failure with probability at most $(1-p)^L$.

    \item
    The number $J$ of cycles before the first that reaches the warning phase satisfies $\mathbb{E}[J] \ge (1-q)/q$, where $q = \mathbb{E}[(1-p)^m]$ is the average of $(1-p)^m$ over the distribution of the healthy phase length $m$.
\end{enumerate}
\end{proposition}

\begin{proof}\leavevmode
\begin{enumerate}
  \renewcommand{\labelenumi}{(\alph{enumi})}
  \item
  Given the history, each step of the healthy phase passes without a reset with probability $1-p_t \le 1-p$.  By the chain rule all $m$ steps pass with a probability of at most $(1-p)^m$.   If $p_t \ge p$ extends to the warning phase, the same argument gives a failure probability of at most $(1-p)^L$.

  \item Treat each cycle as a trial that succeeds if it reaches the warning phase.  Each cycle's healthy phase is drawn afresh from the same distribution, independent of earlier cycles.  Averaging (a) over its length, each trial succeeds with probability at most $q$.  Now let $G$ have the geometric distribution with success probability $q$,  counting the unsuccessful trials before the first success, so $P(G \ge j) = (1-q)^j$ and $\mathbb{E}[G] = (1-q)/q$. Since, given the earlier trials, no trial succeeds with probability greater than $q$, $P(J \ge j) \ge (1-q)^j = P(G \ge j)$  for every $j$.  Hence $J$ is no less than $G$ in distribution, and so  $\mathbb{E}[J] \ge \mathbb{E}[G] = (1-q)/q$.\qedhere
\end{enumerate}
\end{proof}

Undirected exploration is known to need time exponential in the distance to the goal when a random action is more likely to move the agent away from the goal than towards it~\cite{whitehead1991complexity}.  Reset problems are worse:  one reset undoes all progress, so while the reset probability stays above some $p>0$, the time grows exponentially with the length of the healthy phase.  Under a uniform initial policy on four synthetic units, a unit with a typical life of 40 decisions fails with probability about $10^{-8}$.

\begin{figure}[t]
  \centering
  \includegraphics[width=\columnwidth]{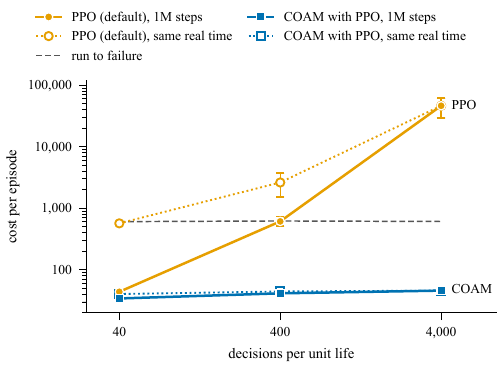}
  \caption{Test cost per episode after one million training steps (solid) and after the same real training time, 10k, 100k and 1M steps (dotted), as each unit's life is divided into more fine-grained steps (synthetic maintenance, four units; mean and 95\% confidence interval over 10 seeds).}
  \label{fig:trap-scaling}
\end{figure}

Figure~\ref{fig:trap-scaling} tests this directly by lengthening the healthy phase.  We keep the synthetic environment's physics but divide each unit's life into 40, 400 or 4,000 steps on average, scaling the environment's time quantities and adjusting PPO's discount, generalised advantage estimates and entropy settings to match.  Under the uniform policy, about one cycle in 750, 750,000 or 750 million ends in a failure on average.  After one million steps, unmasked PPO's cost rises from 7\% of the run-to-failure cost to 98\% and then 76 times it; with equal real training time, from 94\% to 4 and 76 times.  \coam stays at 6--8\%.

\paragraph{Rare failures make resets appear like pure cost.}  A reset's cost is certain and immediate, while its benefit, a failure averted, appears only for resets made during the warning phase.  For most of a unit's life, resetting now rather than one step later wastes just one step of life, so the value of the two choices barely differs, and the finer the time step, the smaller the gap.  The agent must resolve this gap against a noisy return, in which the fleet-level reward mixes in every other unit's costs, and it can do so only in the states near failure, which exploration rarely reaches.  Its resets are therefore badly timed:  at 16 units, unmasked PPO resets units with three to nine times as much life as \coam does, yet 13--39 units per episode still fail, against fewer under \coam.  A stochastic policy also hides part of this during training: near a failure it needs only a moderate chance of a reset at each of the last few steps.  The deployed policy acts deterministically and greedily, and a reset whose probability is split across every subset of units containing it may never be the single most likely action.  At 16 units, unmasked PPO fails two to five times as often at test as in its last 50k training steps, whereas \coam fails equally rarely in both.

\paragraph{Standard remedies do not remove the problem.} Table~\ref{tab:remedies} tests the usual remedies, each tuned on validation episodes and, unless stated, trained for one million steps like \coam.  \emph{Longer training} helps only partly: given 10--20 times \coam's budget, unmasked PPO still ends 30--75\% above \coam, resetting units too early.  \emph{Directed exploration} with random network distillation~\cite{burda2019exploration} cuts its cost by 43--64\%, yet it stays 2.6--6.5 times \coam's.  \emph{Potential-based shaping}~\cite{ng1999policy} on \coam's predictor leaves it 5--16 times as costly, and \emph{hyperparameter tuning} with \coam's search budget leaves it 1.7--7 times as costly.  \emph{Adding each unit's age} does not help.  Unmasked PPO still ends up 6--25 times as costly as \coam.

\begin{table*}[t]
\centering
\small
\begin{tabular}{@{}lrrrrrrr@{}}
\toprule
 & \multicolumn{6}{c}{Unmasked PPO} & \\
\cmidrule(lr){2-7}
Environment & Default & + RND & + Shaping & + Age & Tuned & Long training & COAM + PPO \\
\midrule
Synthetic maintenance & 1{,}561 $\pm$ 208 & 887.3 $\pm$ 90.1 & 1{,}840 $\pm$ 299 & 1{,}331 $\pm$ 1{,}427 & 258.6 $\pm$ 16.0 & 229.2 $\pm$ 22.8 & \textbf{150.6 $\pm$ 3.2} \\
Batteries & 493.9 $\pm$ 120.6 & 275.2 $\pm$ 54.5 & 674.9 $\pm$ 142.3 & 1{,}037 $\pm$ 677 & 89.7 $\pm$ 22.2 & 57.0 $\pm$ 15.9 & \textbf{42.1 $\pm$ 1.4} \\
C-MAPSS & 1{,}186 $\pm$ 161 & 421.8 $\pm$ 54.7 & 1{,}756 $\pm$ 230 & 1{,}529 $\pm$ 767 & 895.8 $\pm$ 78.5 & 214.1 $\pm$ 55.7 & \textbf{123.6 $\pm$ 1.2} \\
Cash machines & 1{,}720 $\pm$ 141 & 633.9 $\pm$ 44.2 & 1{,}287 $\pm$ 116 & 1{,}412 $\pm$ 339 & 711.6 $\pm$ 21.7 & 328.6 $\pm$ 12.8 & \textbf{241.6 $\pm$ 2.7} \\
\bottomrule
\end{tabular}
\caption{Test cost per episode of unmasked PPO with standard remedies, and of \coam, with 16 units (mean $\pm$ 95\% confidence interval over 10 seeds; 3 seeds with each unit's age added to the observation, 5 for long training).}
\label{tab:remedies}
\end{table*}

\section{Co-Optimised Action Masking}
\label{sec:coam}
\coam escapes the reset trap by leaving a standard RL agent only the decisions that the predictor cannot settle.  It places a two-sided band on each unit's predicted level, and the agent only acts inside it.  The band divides the work between supervised learning and RL.  The predictor, typically a supervised model of remaining life, estimates how close each unit is to its limit without any exploration.  The RL agent learns by acting how to respond, weighing prices, the crew limit and the rest of the fleet.  The band confines the agent's exploration to where it is useful.

\begin{figure}[t]
  \centering
  \includegraphics[width=\columnwidth]{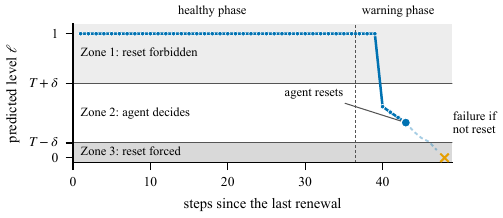}
  \caption{\coam's band on one synthetic unit's predicted level over one cycle.  The agent resets the unit in Zone~2.  The dashed line shows the rest of the life had it not been reset.}
  \label{fig:band}
\end{figure}

\paragraph{The level and the band.}  The predictor, fixed before RL training begins, estimates each unit's remaining life.  The estimate is capped at $\tau_{\max}$ steps, beyond which a unit counts as healthy, and divided by $\tau_{\max}$, giving the level $\lvl = \min(\hat{\tau}, \tau_{\max}) / \tau_{\max} \in [0, 1]$, where 1 means healthy and 0 means the limit.  The band, with centre $T$ and a half-width $\delta$, splits the level into three zones.  In Zone 1 ($\lvl > T + \delta$) the unit is predicted to be far from its limit, and resetting it is forbidden.  In Zone 3 ($\lvl < T - \delta$) the unit is close to its limit, and a reset is forced.  In Zone 2 the agent decides (Figure~\ref{fig:band}).  Each zone removes one of the two errors of Section~\ref{sec:trap}.  Zone 1 prevents resets of healthy units, so every cycle reaches the warning phase (Proposition~\ref{prop:trap} with $p_t=0$), provided the predictor does not warn too early.  Zone 3 resets units near their limit even if the agent has not learnt to, as long as the predictor warns before the failure (Section~\ref{sec:analysis}).

\paragraph{Masked actions.}  At most $M$ units can be reset per step, thus the action space is the set of crew-feasible subsets of units.  The mask removes every subset that resets a Zone 1 unit or resets fewer Zone 3 units than the crew allows.  When more units are in Zone 3 than the crew can reset, the agent chooses which to reset.  For PPO we use \texttt{MaskablePPO} from SB3-Contrib~\cite{raffin2021sb3}, which implements invalid-action masking~\cite{huang2022closer} by setting the logits of masked actions to $-\infty$.  SB3-Contrib has no masked QR-DQN implementation, so we extend its QR-DQN implementation to apply the mask wherever an action is chosen.  Greedy, exploratory and warm-up action selection is restricted to the allowed actions, as is the maximisation of the Bellman target.  The mask depends only on the observed levels, so it is recomputed from the observations in the replay buffer.  Unmasked QR-DQN runs through the same code with every action allowed.  The agent inside the mask keeps its default hyperparameters, and the mask is part of the deployed policy.  \coam changes neither the reward nor the learning algorithm itself:  any RL algorithm that accepts an action mask can be used, and the band adds two parameters.

\paragraph{Co-optimising the band.}  The two thresholds are chosen to minimise the whole-episode cost, the quantity an operator cares about, by tuning them as hyperparameters of \coam:  each candidate band is scored by training an RL agent inside it.  A Tree-structured Parzen Estimator~\cite{bergstra2011algorithms} in Optuna~\cite{akiba2019optuna}, with median pruning~\cite{golovin2017vizier}, searches the thresholds on validation episodes.  This is the tuner that RL Zoo~\cite{raffin2020zoo} uses for PPO.  The search gets exactly the protocol and budget given to the search over the unmasked agent's hyperparameters (three independent searches of 10 million environment steps each, keeping the best by validation cost), so neither method receives more tuning than the other.  Test episodes are never used for any choice.

\section{Why \coam Works}
\label{sec:analysis}
Section~\ref{sec:trap} showed that unmasked agents time their resets badly.  A reset's cost is certain and immediate, but its benefit, a failure that does not happen is never seen directly: the agent learns it only from failures after resets it did not make, which are rare and arrive late.  Unmasked agents therefore reset healthy units, and when deployed greedily they fail to reset units near failure.  Timing is also hard to learn because its consequences span cycles: a reset made too early shows only as the next reset coming sooner.  \coam splits this problem into three parts, each handled by the tool suited to it.  The predictor estimates how close each unit is to its limit.  The band search sets how early resets are allowed and how late they are forced.  It scores each band by whole-episode cost, so it weighs the cost of resetting early, which shows only in later cycles, against the risk of a failure from resetting too late, without having to trace each cost back to the decision that caused it, the step Section~\ref{sec:trap} shows RL finds hard.  The RL agent chooses when to reset within Zone 2, and Theorem~\ref{thm:timing} shows that inside the band, timing mistakes have bounded cost.

\paragraph{Setting}  Consider one unit.  A reset costs $c_r \cdot d_t$, where the price $d_t \in [d_{\min}, d_{\max}]$ varies independently of the agent's actions, and a failure costs $c_f \ge c_r \cdot d_{\max}$. We write $g$ for the long-run average cost per step of a policy. Both a reset and a failure renew the unit, so its time in service divides into cycles, and $g$ is the total cost of the cycles divided by their total length.  The unit's degradation is unaffected by actions until it is reset.  Let $\tau_F$ be the first step of a cycle at which the predicted level falls below $T-\delta$, the latest point at which \coam lets the unit run.  Let $\tau_1 \le \tau_F$
be the first step at which it falls below $T + \delta$, the earliest point at which \coam lets it be reset.  We make two assumptions.  Timely warning:  the unit fails before $\tau_F$ with probability at most $\epsilon$, the predictor's miss rate at the forcing threshold.  Independent units:  apart from the shared price, units do not interact, and the crew can carry out every forced reset when due, which holds on at least 96\% of steps in our environments.

\begin{theorem}\label{thm:timing}
Let $g_\pi$ be the long run average cost per stop of a policy $\pi$.
\begin{enumerate}
  \renewcommand{\labelenumi}{(\alph{enumi})}
  \item
  Without a mask, a policy that never resets voluntarily runs every unit to failure, and $g_\pi \ge c_f / \mathbb{E}[L]$, where $L$ is the units life.
  \item
  With \coam's band and no misses ($\epsilon = 0$), every policy $\pi$ that the mask allows, however it times resets, satisfies

  \[
    \frac{c_r \cdot d_{\min}}{\mathbb{E}[\tau_F]} \;\le\; g_\pi \;\le\; \frac{c_r \cdot d_{\max}}{\mathbb{E}[\tau_1]}
  \]

   \item
   If a unit fails before $\tau_F$ with probability $\epsilon$, the upper bound in (b) becomes $c_r \cdot d_{\max} / m_1 + \frac{\epsilon}{1-\epsilon} \cdot c_f / m_1$, where $m_1 = \mathbb{E}[\tau_1 \mid \text{no miss}]$ is the mean of $\tau_1$ over the cycles without a miss.
   
\end{enumerate}
\end{theorem}

\begin{proof}[Proof sketch]
\renewcommand{\labelenumi}{(\alph{enumi})}
\begin{enumerate}
\item 
    Every cycle lasts one life and ends in a failure costing $c_f$.

\item
    Each cycle ends in one reset between $\tau_1$ and $\tau_F$, costing between $c_r \cdot d_{\min}$ and $c_r \cdot d_{\max}$; average over cycles.

\item 
    A missed cycle costs at most $c_f$ and can fail at any step.  The other cycles cost at most $c_r \cdot d_{\max}$ and last at least $\tau_1$ steps.  Thus the expected cost per cycle is at most  $(1-\epsilon) \cdot c_r \cdot d_{\max} + \epsilon \cdot c_f$ and its expected length is at least  $(1-\epsilon) \cdot m_1$.
\end{enumerate}
\end{proof}

Without the mask, the cost of late resetting grows linearly with the failure cost.  Inside the band, no timing mistake can cost a failure, and the worst-timed allowed policy costs at most $(d_{\max}/d_{\min})\,(\mathbb{E}[\tau_F]/\mathbb{E}[\tau_1])$ times the best, with no dependence on failure cost, which the agent never has to learn.  Both zones have a role in the bound:  Zone 3 excludes the failure cost, and Zone 1 prevents resets outside the warning period.  The band search chooses this window on whole episodes, and the agent learns to reset within it from every cycle.  Zone 1 prevents the random resets that, by Proposition~\ref{prop:trap}, keep an exploring agent from reaching the states in which a reset is helpful ($p_t=0$).  Thus every cycle reaches Zone 2, and Zone 3 ensures that no lesson costs a failure.  The forcing zone also acts whatever the agent's action probabilities, so the deployed greedy policy is as safe as the sampling one used in training.  This holds only if the predictor warns before failure (part (c)).  Predictor misses reintroduce failures, and their accompanying rare, delayed signal, that unmasked agents fail to learn from.  The rate of misses can be measured before agent training.  Here $\epsilon$ is the miss rate at the forcing threshold $T-\delta$.  The band search can lower it by forcing earlier resets, at the cost of shorter cycles, but cannot remove failures that the predictor never warns about.

\section{Experiments}
\label{sec:experiments}
Our experiments ask whether \coam avoids the reset trap and how it compares with standard RL techniques and with the rules used in practice, what learning costs in failures, whether both zones are needed, how that changes as the fleet grows, and whether the predictions of Theorem~\ref{thm:timing} hold.

\subsection{Environments}
Table~\ref{tab:envs} summarises the four environments.  Synthetic maintenance simulates units whose sensor reading falls before failure.  Its predictor fits a straight line to the last five noisy readings and extends it to zero.  The other three environments replay recorded lives: lithium-ion cells cycled to the end of their life~\cite{severson2019data}, turbofan engines from the C-MAPSS run-to-failure simulations~\cite{saxena2008damage}, and the daily withdrawals of 111 UK cash machines~\cite{godahewa2021monash}.  For batteries and C-MAPSS the level comes from a gradient-boosted model of remaining life, and for cash machines from a seasonal forecast of withdrawals.  Each predictor is fitted on training units only.  Fleets have 4, 8 and 16 units and a crew of two.

\begin{table*}[t]
\centering
\small
\begin{tabular}{@{}lllll@{}}
\toprule
Domain (unit) & Reset & Failure & Predictor & Data \\
\midrule
\emph{Synthetic maintenance} (asset) & maintain & lifetime reached    & trend fit & simulated\\
\emph{Batteries} (Li-ion cell)       & replace & capacity below 80\% & GBM       & lab measurements~\cite{severson2019data} \\
\emph{C-MAPSS} (turbofan engine)      & replace & engine failure     & GBM       & NASA benchmark~\cite{saxena2008damage} \\
\emph{Cash machines} (machine)   & refill      & runs out of cash        &  seasonal forecast  & withdrawal records~\cite{godahewa2021monash} \\
\bottomrule
\end{tabular}
\caption{The four evaluation environments.  The COAM band acts on the predictor's estimate of each unit's time to failure. GBM: gradient boosting machine.}
\label{tab:envs}
\end{table*}

A failure costs more than a planned repair, because the unit is out of service until the repair is made.  On the Swedish rail network, a failure costs 6.6 times a planned repair once train delays are counted~\cite{stenstrom2016preventive}.  The reference offshore wind farm of \citeauthor{dinwoodie2015reference}~\shortcite{dinwoodie2015reference} put a major failure at 30 to 50 times a scheduled preventative maintenance visit.  We set a failure to cost 15 times an average reset, within this range.  We do not simulate the outage itself, a failed unit is renewed at once, and the failure cost includes the cost of the outage.  In three domains the lives come from published datasets and the predictors are fitted to them; the costs are the main part we set ourselves, so we take them from the published ranges above and use the same ratio of 15 in every domain, so that differences between domains come from the data rather than from our choices.  To check that our conclusions do not depend on this choice, we also compare \coam with unmasked PPO at ratios of 2, 5 and 30.

Opportunity-based maintenance models let preventive work happen at good moments that arrive at random~\cite{dekker1992opportunity}.  In the maintenance domains good moments likewise come at random, through a price that switches between a cheap and a dear regime, each lasting ten steps on average, since a reset cannot wait long.  The cost of a repair depends on when it is made, through the output lost and the weather and crew available at the time~\cite{papadopoulos2022seizing}, which matters most where output is valuable, and through higher labour rates at night and at weekends.  We set cheap and dear prices at 0.3 and 1.7 times the mean.  For cash machines the price follows each machines route schedule, which the agent sees a week ahead.  It is 1 on the route day, 2 on other weekdays and 3 at weekends and bank holidays, scaled to a mean of 1.  A reset costs twice the current price, so a failure costs as much as 8.8 resets when the price is dear and 50 when it is cheap, within the span of published ratios above.  Indirect costs such as lost output are hard to quantify~\cite{dekker1996applications}, so the gaps between cheap and dear prices (5.7 in the maintenance domains and 3 for cash machines) are stylised.  We also test gaps of 2.3 and 19 (1.5 and 10 for cash machines); with the \coam band left as tuned, \coam is again cheaper than unmasked PPO in every domain and every seed, by a factor of 4.6 to 22.

\subsection{Training and Evaluation}
\coam's band and the hyperparameters of unmasked PPO are searched with the same tuner and the same budget: three independent searches of ten million environment steps each, in which every trial trains five seeds for 200,000 steps, keeping the search with the lowest validation cost.  The unmasked search covers RL Zoo's space for PPO; inside the band, PPO keeps its defaults.  For QR-DQN, which we evaluate with 16 units, the learning rate and the length of exploration phase are chosen on the unmasked agent's validation cost and reused unchanged for \coam, which favours the baseline.  Each method is then trained with ten seeds for one million steps, and we report the mean test cost with a 95\% confidence interval over seeds.

\subsection{Results}
Table~\ref{tab:main} gives the test costs with 16 units.  With PPO, \coam has the lowest cost in every domain; with QR-DQN it is cheaper than the unmasked agent in all four, though on batteries the difference (59.6 against 62.3) is within the confidence intervals.  A tuned fixed-interval rule is 1.6 to 5 times as costly as a tuned threshold rule, the alarm-based practice, so we compare with the latter.  At the main costs \coam is 3-38\% cheaper than the threshold rule, and 1.7 to 7 times cheaper than PPO tuned with the same search budget; unmasked PPO, tuned or not, ends above the threshold rule in every domain.  \coam's advantage is largest early: after 25,000 steps it is already cheaper than PPO after a million, in all four domains.

Failures during training matter whenever an agent learns on, or close to a real system.  Over a million training steps with 16 units, unmasked PPO causes 33-425 as many failures as \coam, and unmasked QR-DQN 10 to 48 times as many.

\begin{table*}[t]
\centering
\small
\setlength{\tabcolsep}{5pt}  
\begin{tabular}{@{}lrrrrrrr@{}}
\toprule
 & \multicolumn{2}{c}{Rules} & \multicolumn{3}{c}{PPO} & \multicolumn{2}{c}{QR-DQN} \\
\cmidrule(lr){2-3} \cmidrule(lr){4-6} \cmidrule(l){7-8}
Environment & \begin{tabular}[b]{@{}r@{}}Run to\\failure\end{tabular} & \begin{tabular}[b]{@{}r@{}}Control limit\\(tuned)\end{tabular} & Default & Tuned & COAM & Default & COAM \\
\midrule
Synthetic maintenance & 2{,}448 & 177.3 $\pm$ 8.0 & 1{,}561 $\pm$ 208 & 258.6 $\pm$ 16.0 & \textbf{150.6 $\pm$ 3.2} & 201.8 $\pm$ 12.0 & 161.3 $\pm$ 2.5 \\
Batteries & 940.8 & 68.3 $\pm$ 3.8 & 493.9 $\pm$ 120.6 & 89.7 $\pm$ 22.2 & \textbf{42.1 $\pm$ 1.4} & 62.3 $\pm$ 6.4 & 59.6 $\pm$ 5.0 \\
C-MAPSS & 2{,}337 & 168.0 $\pm$ 8.0 & 1{,}186 $\pm$ 161 & 895.8 $\pm$ 78.5 & \textbf{123.6 $\pm$ 1.2} & 167.0 $\pm$ 6.8 & 134.5 $\pm$ 2.3 \\
Cash machines & 3{,}424 & 250.2 $\pm$ 3.8 & 1{,}720 $\pm$ 141 & 711.6 $\pm$ 21.7 & \textbf{241.6 $\pm$ 2.7} & 315.4 $\pm$ 21.9 & 245.2 $\pm$ 2.7 \\
\bottomrule
\end{tabular}
\caption{Test cost per episode, 16 units, after one million training steps; mean $\pm$ 95\% confidence interval (lower is better; bold: lowest).}
\label{tab:main}
\end{table*}

\begin{figure}[t]
\centering
\includegraphics[width=\columnwidth]{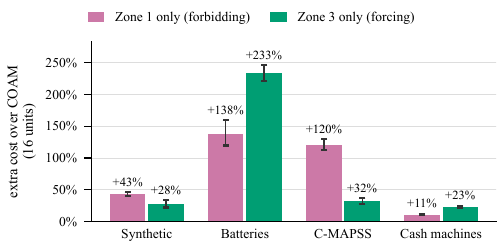}
\caption{Which zone does the work, with 16 units: extra test cost after one
million training steps of \coam with only one zone, relative to \coam with both
(mean over ten seeds, bootstrap 95\% confidence interval).}
\label{fig:zones}
\end{figure}

\paragraph{Which zone does the work.} Figure~\ref{fig:zones} removes one zone at a time: forcing alone (Zone~3) costs 23\% to 233\% more than the full mask, and forbidding alone (Zone~1) 11\% to 138\% more, so both zones are needed.  Removing Zone 1 costs at most 13\% with four or eight units but up to 233\% with sixteen: the joint action space rises from 11 actions to 137, most of which reset a unit that still looks healthy, and Zone 1 removes them before the agent wastes its exploration on them.  The gap to unmasked PPO grows with the fleet as well, on batteries from 1.5 times \coam's cost with four units to 12 times with sixteen.

\subsection{Testing the Analysis}
The first two tests check predictions of Theorem~\ref{thm:timing}; the third rules out another explanation of the trap.

\paragraph{Failure cost.} By parts (a) and (b) of Theorem~\ref{thm:timing}, an agent that under-resets pays in proportion to the failure cost, while \coam's cost does not depend on it; by part (c) it enters \coam's cost only through the failures the predictor misses.  In addition to our cost ratio 15, we test ratios of 2, 5 and 30 in every domain, with the band left as tuned at 15 (three seeds), so that \coam meets failure costs it was not tuned for.  \coam's cost changes by at most 10\% in three domains.  On batteries it rises by 49\% at ratio 30, almost all of it form the 0.3 failures per episode that its predictor still misses, the term that (c) adds.  Unmasked PPO goes from 1.1 to 2.1 times \coam's cost at ratio 2 to 8 to 23 times at ratio 30.  Cheap failures lower the price of the trap but do not remove it.  At ratio 2 the unmasked agent still fails 7 to 93 times per episode, against fewer than once for \coam.

\paragraph{Missed failures.} By part (c), failures that the predictor misses bring the failure cost back, in proportion to the miss rate $\epsilon$.  To test this, a share $\epsilon =$ 0.1, 0.2, or 0.4 of lives is silent: the predictor reports the unit as healthy until it fails, for both agents (16 units, band left as tuned, three seeds).  At least 90\% of \coam's failures are then silent ones, so its extra cost is the price of the misses, and in all twelve settings, its cost stays below the bound of part (c).  Its advantage shrinks accordingly, from 7 to 12 times cheaper than unmasked PPO with no misses to 3 to 5 times at $\epsilon = 0.1$ and 1.3 to 1.9 times at $\epsilon = 0.4$, but \coam stays cheaper in every domain, at every miss rate and in every seed.  Since $\epsilon$ and $m_1$, the mean time from a reset until the unit enters the band, can be estimated before training, so can this bound.

\paragraph{Discounting.}  The trap is not an artefact of a short look-ahead.  Each predictor looks at most 20 steps ahead, so a reset made on its warning prevents a failure due within about 20 steps, and PPO's default discount ($\gamma = 0.99$) still gives a cost 20 steps ahead 82\% of its weight.  The hyperparameter search behind tuned PPO tried discounts from 0.97 to 0.999, look-aheads of about 33 to 10,000 steps; it chose one below the default in three domains, and the tuned agent still costs 1.7 to 7 times as much as \coam (Table~\ref{tab:main}).  With enough training the unmasked agent does learn to prevent most failures, by 2 million steps in the three maintenance domains and 3 million on cash machines (Table~\ref{tab:remedies}), so its look-ahead is long enough.  What it lacks is experience of failures, and the mask that makes that experience unnecessary: Zone~3 resets the unit before it fails, leaving the agent only the timing to learn.

\section{Related Work}
\label{sec:related}
\paragraph{Action masking and shielding.} Masking invalid actions is standard practice in large discrete action spaces~\cite{huang2022closer}, and shields block unsafe actions using a formal model of the environment~\cite{alshiekh2018safe}.  In both, the mask encodes a fixed rule.  The \coam mask is driven by a learned predictor, both forbids and forces actions, and has thresholds tuned on whole-episode cost.  Section~\ref{sec:trap} explains why this problem class needs it.

\paragraph{Exploration.} Undirected exploration can take time exponential in the size of the problem~\cite{whitehead1991complexity,thrun1992efficient}, and even exact softmax policy gradient can be exponentially slow~\cite{li2021softmax}.  Directed methods such as bootstrapped DQN~\cite{osband2016deep} and random network distillation~\cite{burda2019exploration} address this in general.  In our experiments random network distillation does not remove the reset trap.

\paragraph{Shaping and safe RL.} Potential-based shaping leaves the optimal policy unchanged~\cite{ng1999policy}, and in our experiments it does not remove the trap either.  Safety critics~\cite{srinivasan2020learning,bharadhwaj2021conservative} learn which actions to avoid from the agent's own experience, including the failures they are meant to prevent; \coam takes that knowledge from a predictor trained on historical run-to-failure data, so the agent need not fail in order to learn it.

\paragraph{Maintenance.}  Deep RL has been applied to inspection and maintenance planning~\cite{andriotis2019,zhang2020}, with an unconstrained agent.  Andriotis and Papakonstantinou~\shortcite{andriotis2021} add risk and budget constraints through Lagrangian relaxation, so the agent learns to respect them; \coam enforces its constraints at the action level, with a mask.  Benchmarks for this setting~\cite{leroy2023,bhustali2026} like earlier work~\cite{andriotis2021}, model deterioration as a hidden damage state seen only through inspections the agent chooses to make, so failure remains a probability, and they charge it as an expected risk at every step:  the failure cost times the current probability of failure.  In our setting each unit is monitored at every step, a predictor learned from from that data warns that a particular unit is about to fail, and costs arrive when failures occur, as they are accounted in practice.  Classical theory gives control-limit policies for a single unit~\cite{derman1963,kolesar1966}, which our forcing threshold resembles; the RL agent handles the fleet, crew and price couplings that classical results exclude.
\section{Limitations and Conclusion}
\label{sec:conclusion}
Three of our four domains replay recorded lives, so the degradation the agents face is measured rather than modelled.  The costs, the prices and the fleets are ours.  A failure costs as much as 15 resets at the average price, which sits within the published range, and the price of a reset varies with when it is made, as in opportunity-based maintenance models (Section~\ref{sec:experiments}), but the size of the price gap is stylised.  We therefore test failure-cost ratios from 2 to 30 and price gaps from 1.5 to 19, and \coam stays cheaper than unmasked PPO in every domain.  The crew of two was never varied.  The theory is for independent units and assumes the crew can make every forced reset, which holds on at least 96\% of steps in our experiments.  The method is only as good as its predictor, and when a predictor misses, Zone 1 can turn the miss into a failure by blocking an early reset the agent would otherwise have made.  \coam is cheaper than the tuned control-limit rule in every setting we ran, by 15 to 38\% in the maintenance domains with sixteen units, because it times its resets within the band.  On cash machines that margin shrinks inversely to fleet size, from 37\% with four machines to 3\% with sixteen.  The crew-feasible action space grows as the fleet size raised to the crew size, so larger fleets and crews will need policies factored over units or groups of units.

Standard RL falls into the reset trap wherever acting early is wasteful and acting late is costly.  It appears in two algorithm families and four domains, and more training narrows it without closing it.  A two-sided mask on a predictor's output, with its thresholds tuned on whole-episode cost, removes it with two parameters' worth of search, and Theorem~\ref{thm:timing} gives the condition, a predictor that warns in time.

\bibliographystyle{named}
\bibliography{refs}

\end{document}